\documentclass[letterpaper, 10 pt, conference]{ieeeconf}

\IEEEoverridecommandlockouts
\usepackage{cite}
\usepackage{amsmath,amssymb,amsfonts}
\usepackage{algorithmic}
\usepackage{textcomp}
\usepackage[dvipsnames, table]{xcolor}
\usepackage[T1]{fontenc}
\usepackage{scalerel}
\usepackage{siunitx}
\usepackage{comment}
\usepackage{pgffor}
\usepackage[dvipsnames]{xcolor}
\usepackage{graphicx}
\usepackage{subfigure}
\usepackage{subfloat}
\usepackage{subcaption}
\usepackage{multirow}
\usepackage[ruled,vlined]{algorithm2e}
\usepackage{bm}
\usepackage{url}
\usepackage{diagbox} % Table
\usepackage{balance}
\usepackage{lipsum}  
\usepackage{soul}
\usepackage{subcaption}
\usepackage{wrapfig}
\usepackage{pifont}
\usepackage{hyperref}
\usepackage{eso-pic}
\newcommand\AtPageUpperMyright[1]{\AtPageUpperLeft{%
 \put(\LenToUnit{1.8cm},\LenToUnit{-1cm}){%
     \parbox{\textwidth}{\raggedleft\fontsize{9}{11}\selectfont #1}}%
 }}%
\newcommand{\conf}[1]{%
\AddToShipoutPictureBG*{%
\AtPageUpperMyright{#1}
}
}

\begin{document}

\newcommand{\cmark}{\text{\ding{51}}}
\newcommand{\xmark}{\text{\ding{55}}}

\newcommand\gabriele[1]{\textcolor{red}{#1}}
\newcommand\alberto[1]{\textcolor{orange}{#1}}

\newcommand{\letizia}[1]{{\color{black}#1}}
\newcommand{\changes}[1]{{\color{black}#1}}

\newcommand{\katerina}[1]{{\color{black}#1}}
\newcommand{\icra}[1]{{\color{black}#1}}
% \history{Date of publication xxxx 00, 0000, date of current version xxxx 00, 0000.}
% \doi{10.1109/ACCESS.2024.0429000}

\title{AV-Sim: a fully customizable Audio-Visual Simulator}
% \author{Alberto Dionigi\authorrefmark{1}, \IEEEmembership{Member, IEEE},
% Katerina Vinciguerra\authorrefmark{2}, Letizia Marchegiani\authorrefmark{2}, and Gabriele Costante\authorrefmark{1},
% \IEEEmembership{Member, IEEE}}

% \address[1]{Department of Engineering, University of Perugia, 06125 Perugia, Italy. (e-mail: \{alberto.dionigi, gabriele.costante\}@unipg.it).}
% \address[2]{Department of Architecture and Engineering, University of Parma, 43124 Parma, Italy. (e-mail: \{katerina.vinciguerra, letizia.marchegiani\}@unipr.it).}
% \tfootnote{L. Marchegiani and G. Costante acknowledges funding by PNRR-M4C2 – I1.1 – MUR Call for proposals n. 1409 del 14-09-2022 - Bando PRIN 2022 PNRR - ERC sector PE6- Project title: LiSA - Listen, See and Act: fusing audio-video cues to perceive visible and invisible events and develop perception-to-action solutions for autonomous vehicles - Project Code P2022MEBFM- CUP Code D53D23017510001 (CUP Code of the University of Perugia Unit: J53D23015010001) - Funded by the European Union – NextGenerationEU.}

% \markboth
% {Alberto Dionigi \headeretal: AV-Sim: a fully customizable Audio-Visual Simulator}
% {Alberto Dionigi \headeretal: AV-Sim: a fully customizable Audio-Visual Simulator}

% \corresp{Corresponding author: Alberto Dionigi (e-mail: alberto.dionigi@unipg.it).}

%\author{Anonymous Authors}
\author{Alberto~Dionigi$^{1}$\thanks{$^{1}$ The authors are with the Department of Engineering, University of Perugia, 06125 Perugia, Italy {\tt\footnotesize \{alberto.dionigi, gabriele.costante\}@unipg.it}.}
\and Katerina Vinciguerra$^{2}$\thanks{$^{2}$ The authors are with the Department of Architecture and Engineering, University of Parma, 43124 Parma, Italy {\tt\footnotesize \{katerina.vinciguerra, letizia.marchegiani\}@unipr.it}.} \and Letizia Marchegiani$^{2}$ \and Gabriele~Costante$^{1}$
}
\makeatletter
\g@addto@macro\@maketitle{
    \vspace{10pt}
    \setcounter{figure}{0}
    \centering
    \includegraphics[width=\linewidth]{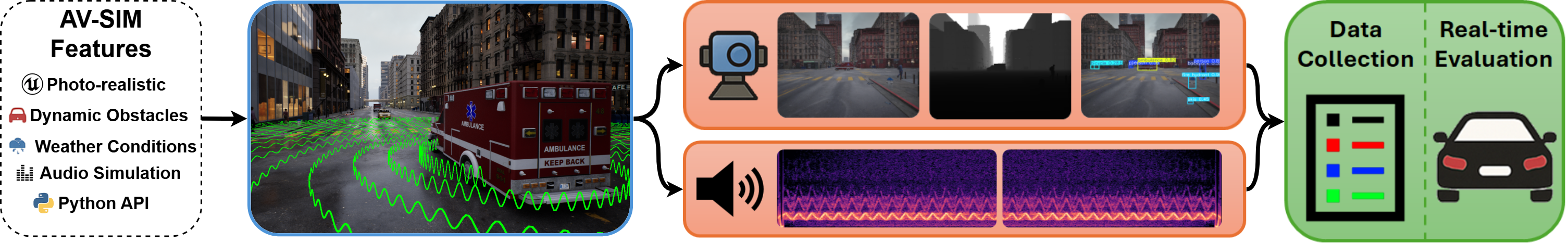}
    \captionof{figure}{\small The proposed simulation framework supports the generation of synchronized audio-visual data, including audio signals from multiple dynamic sources captured by various microphones, as well as visual inputs such as depth, RGB, and semantic segmentation.
    \label{fig:overview}}
    \vspace{-10pt}
}
\makeatother
\maketitle
\conf{\centering This work has been submitted to the IEEE for possible publication. Copyright may be transferred without notice, after which this
version may no longer be accessible.}

\begin{abstract}
Data-driven approaches enhanced autonomous vehicle perception systems, but acquiring large-scale and annotated data for safety-critical scenarios remains a significant challenge. 
Yet, multi-modal perception is essential for robust scene understanding: audio cues like sirens or honks can reveal critical events that may be missed by visual sensors alone.
Even if simulation platforms offer scalable and controlled alternatives, the existing solutions focus primarily on visual modalities, with limited support for audio. 
In this paper we introduce AV-Sim, a fully customizable audio-visual simulator that jointly integrates photorealistic visual rendering with advanced acoustic modeling.
Our simulator enables the generation of realistic and synchronized multi-modal data, and offers an extensive configurability of the sensor suite and the environmental attributes.
We demonstrate the platform’s utility through a use case involving a self-driving car that detects and localizes an approaching ambulance using both audio and visual cues, showcasing AV-Sim’s potential for training and testing multi-modal autonomous systems.
% \icra{Furthermore, we validate the acoustic simulation against real-world data: we train a self-supervised audio encoder solely on AV-Sim audio and evaluate it on real-world recordings.}
\icra{Furthermore, we validate the acoustic simulation against real-world data, showing that representations learned exclusively from AV-Sim generated audio transfer effectively to real-world vehicle-perception tasks.}
% We further assess the realism of the acoustic simulation through a sim-to-real evaluation, showing that representations learned exclusively from AV-Sim audio transfer effectively to real-world vehicle-perception tasks.
% ORIGINAL: \katerina{We further validate the acoustic simulation against real-world data: on three vehicle classification tasks over real recordings, a self-supervised encoder pre-trained solely on AV-Sim audio performs within 2.2 accuracy points of the same encoder pre-trained on real audio.}
\end{abstract}

\section{Introduction} 
\label{sec:intro}
% SHORTED BY AI
Data-driven perception systems have significantly advanced autonomous driving, but their reliance on large, diverse, and annotated datasets makes data collection costly and difficult, particularly for rare or safety-critical scenarios \cite{imagenet_cvpr09,yolov8}. Simulators provide a scalable and safe alternative for training and evaluating autonomous systems \cite{collins2021areview,dionigi2024d}. However, most existing simulators focus on visual modalities \cite{song2021flightmare,dosovitskiy2017carla,shah2018airsim}, while audio remains underexplored. Sound cues such as sirens, horns, and engine noise provide complementary information when visual observations are incomplete or ambiguous. Despite growing interest in audio-visual perception for autonomous driving \cite{schulz2021hearing,jeon2025nonline}, only a limited number of simulators support audio generation \cite{chen2020soundspaces,gan2020threedworld,gao2023sonicverse,gan2020look,chen22soundspaces2}, and few provide realistic and flexible acoustic modeling.

To address this gap, we present AV-Sim, a customizable simulator that jointly generates audio and visual data with fine-grained control over sensor configurations and environmental parameters. AV-Sim combines photorealistic rendering with physics-informed acoustic modeling, including Doppler shifts and air absorption. It supports time-varying sound sources, mobile microphones, and scalable multi-agent configurations. We demonstrate its capabilities in an autonomous-driving scenario involving the detection and localization of an approaching ambulance at an intersection.

\icra{We further evaluate the realism of the generated audio through a sim-to-real experiment. Acoustic representations learned exclusively from simulated data are transferred to a multi-task perception benchmark on real-world data, where they achieve performance comparable to representations learned directly from real-world recordings.} AV-Sim therefore provides a practical framework for developing and evaluating multi-modal perception methods beyond video-only settings.

\section{Related Works} \label{sec:related_works}

Despite recent advances in simulation frameworks for autonomous systems, most of the existing approaches focus on either visual or auditory modalities alone, with very few contributions addressing both. Consequently, in the following, we divide the related work section into Unimodal simulation and Audio-visual simulators.

\noindent \textbf{Unimodal simulation -}
Several simulation frameworks address either visual or acoustic modeling in isolation. Visual simulators are commonly built on Unreal Engine\footnotemark[1] or Unity\footnotemark[2]\footnotetext[1]{\noindent https://www.unrealengine.com  $\;\;\;^2$ https://www.unity.com}, which provide photorealistic rendering and support platforms such as FlightMare \cite{song2021flightmare}, CARLA \cite{dosovitskiy2017carla}, and Microsoft AirSim \cite{shah2018airsim}. However, these game-oriented engines generally render audio from a single listener perspective and do not provide signals at multiple arbitrary locations, limiting their use for microphone-array simulation. On the other hand, acoustic libaries such as PyAcoustic \cite{pyAcoustic} and Pyroadacoustics \cite{damiano2022pyroadacoustics} model sound propagation, also including Doppler effects and atmospheric absorption, while toolkits such as Steam Audio \cite{steamaudio} and the Ambisonic Toolkit \cite{ambisonicsatk} provide spatial-audio rendering for gaming, VR, and immersive applications. 
 \begin{table*}[t]
\centering
\caption{\small Comparison of simulation platforms across key audio-visual capabilities. Audio-Visual represents the integration of audio and visual simulation. Environment: \textit{Multiple} indicates support for diverse prebuilt scenarios, while \textit{Customizable} allows users to design unique environments. Audio-Renderer: \textit{Configurable} enables parameter tuning (\textit{e.g.}, microphone characteristics), and \textit{Customizable} permits low-level modifications to sound rendering. Video-Renderer: \textit{Configurable} supports camera parameter adjustments, while \textit{Customizable} grants control over rendering pipelines. Open-Source: Public code availability.}
% enabling realistic environments to mimic real-world dynamics.
% Urban Scenario: Captures the simulation of outdoor urban environments, including atmospheric conditions like weather customization for temperature, pressure, and humidity on the audio part.
% Acoustic Customization: Refers to the flexibility in configuring sound sources and receivers, including microphone patterns, mobility, and signal-to-noise ratio (SNR) adjustments.
\label{tab:comparison}
\resizebox{\textwidth}{!}{%
\begin{tabular}{c|c|c|c|c|c|c|c|c}
\hline
\multirow{2}{*}{Simulator} & \multirow{2}{*}{Audio-Visual} & \multicolumn{2}{c|}{Environment} & \multicolumn{2}{c|}{Audio-Renderer} & \multicolumn{2}{c|}{Video-Renderer} & \multirow{2}{*}{Open-Source} \\ 
&& Multiple & Customizable & Configurable & Customizable & Configurable & \icra{Customizable} &\\
\hline
SoundSpaces \cite{chen2020soundspaces} & \textcolor{green}{\textcolor{green}{\cmark}} & \textcolor{green}{\cmark} & \textcolor{red}{\textcolor{red}{\xmark}} & \textcolor{red}{\xmark} & \textcolor{red}{\xmark} & \textcolor{green}{\cmark} & \textcolor{green}{\cmark} & \textcolor{red}{\xmark} \\
Sonicverse \cite{gao2023sonicverse} & \textcolor{green}{\cmark} & \textcolor{green}{\cmark} & \textcolor{red}{\xmark} & \textcolor{red}{\xmark} & \textcolor{red}{\xmark} & \textcolor{green}{\cmark} & \textcolor{red}{\xmark} & \textcolor{green}{\cmark} \\
% GWA \cite{tang2022gwa} & \textcolor{red}{\xmark} & \textcolor{red}{\xmark} & \textcolor{red}{\xmark} & \textcolor{green}{\cmark} & \textcolor{green}{\cmark} & \textcolor{red}{\xmark} & \textcolor{red}{\xmark} & \textcolor{green}{\cmark} \\
ThreeDWorld \cite{gan2020threedworld} & \textcolor{green}{\cmark} & \textcolor{green}{\cmark} & \textcolor{red}{\xmark} & \textcolor{red}{\xmark} & \textcolor{red}{\xmark} & \textcolor{green}{\cmark} & \textcolor{red}{\xmark} & \textcolor{green}{\cmark} \\
PyAcoustic \cite{pyAcoustic} & \textcolor{red}{\xmark} & \textcolor{red}{\xmark} & \textcolor{red}{\xmark} & \textcolor{green}{\cmark} & \textcolor{green}{\cmark} & \textcolor{red}{\xmark} & \textcolor{red}{\xmark} & \textcolor{green}{\cmark} \\
Pyroadacoustics \cite{damiano2022pyroadacoustics} & \textcolor{red}{\xmark} & \textcolor{red}{\xmark} & \textcolor{red}{\xmark} & \textcolor{green}{\cmark} & \textcolor{green}{\cmark} & \textcolor{red}{\xmark} & \textcolor{red}{\xmark} & \textcolor{green}{\cmark} \\
AirSim & \textcolor{red}{\xmark} & \textcolor{green}{\cmark} & \textcolor{green}{\cmark} & \textcolor{red}{\xmark} & \textcolor{red}{\xmark} & \textcolor{green}{\cmark} & \textcolor{green}{\cmark} & \textcolor{green}{\cmark} \\
CARLA \cite{dosovitskiy2017carla} & \textcolor{red}{\xmark} & \textcolor{green}{\cmark} & \textcolor{green}{\cmark} & \textcolor{red}{\xmark} & \textcolor{red}{\xmark} & \textcolor{green}{\cmark} & \textcolor{green}{\cmark} & \textcolor{green}{\cmark} \\
% Unreal Engine \cite{unrealengine} & \textcolor{green}{\cmark} & \textcolor{red}{\xmark} & \textcolor{red}{\xmark} & \textcolor{green}{\cmark} & \textcolor{red}{\xmark} & \textcolor{red}{\xmark} & \textcolor{green}{\cmark} & \textcolor{red}{\xmark} \\
SoundSpaces 2.0 \cite{chen22soundspaces2} & \textcolor{green}{\cmark} & \textcolor{green}{\cmark} & \textcolor{red}{\xmark} & \textcolor{green}{\cmark} & \textcolor{red}{\xmark} & \textcolor{green}{\cmark} & \textcolor{green}{\cmark} & \textcolor{red}{\xmark} \\
\textbf{AV-Sim (Ours)} & \textcolor{green}{\cmark} & \textcolor{green}{\cmark} & \textcolor{green}{\cmark} & \textcolor{green}{\cmark} & \textcolor{green}{\cmark} & \textcolor{green}{\cmark} & \textcolor{green}{\cmark} & \textcolor{green}{\cmark} \\
\hline
\end{tabular}}
\vspace*{-1.5em}
\end{table*}

%%%%%%%%%% SHORTED AUDIO-VISUAL VERSION %%%%%%%%%%%%

\noindent \textbf{Audio-visual simulation -} Nevertheless, only a few frameworks jointly simulate audio and visual information \cite{chen2020soundspaces, gan2020threedworld, gao2023sonicverse, gan2020look, chen22soundspaces2}, and most focus on indoor environments or provide limited scene flexibility. SoundSpaces \cite{chen2020soundspaces} pre-computes realistic room impulse responses for source-receiver pairs on a discrete grid, while ThreeDWorld \cite{gan2020threedworld} supports non-discretized scenes but restricts acoustic rendering to simple geometries. Sonicverse\cite{gao2023sonicverse} and Look \cite{gan2020look} use the Resonance Audio API \cite{gorzel2019efficient}, which provides binaural spatial audio intended primarily for VR/AR and interactive media.

SoundSpaces 2.0 \cite{chen22soundspaces2} overcomes most of the limitations of its predecessor by supporting arbitrary mesh environments and accounting for material and microphone properties, but it does not model moving sound sources or Doppler effects. It also provides only omnidirectional microphones and does not allow custom background noise or SNR settings. Furthermore, its visual component is strictly coupled to Habitat-Sim \cite{szot2021habitat}, limiting support for custom and dynamic scenes as well as changing lighting and weather conditions.

\subsection{Contribution}
Despite the significant advances, Table \ref{tab:comparison} highlights that existing audio-visual simulators still have limitations that hinder their applicability.
To overcome these issues, in this paper, we introduce \textit{AV-Sim} which, to the best of our knowledge, is the first fully customizable framework specifically tailored for audio-visual simulation. %Moreover, AV-Sim has multiple novel features:
Besides the flexibility that it offers on the multi-modal dimension, AV-Sim presents multiple novel features in the simulation capabilities of the single modalities as well: 
\begin{itemize}
    \item \textbf{Video:} visual rendering is based on Unreal Engine 5, which provides multiple cameras such as RGB, Depth and Segmentation. Furthermore, dynamic effects like traffic, crowd, light changing, and weather conditions can be added to the simulation.
    \item \textbf{Audio:} multiple microphones and multiple sound sources can be deployed, and they can be both static and dynamic. Sound propagation characteristics like air absorption and Doppler effect are taken into account, and custom background noise with configurable SNR can be specified.
\end{itemize}
As a use case, we study emergency vehicle detection and localization through three approaches: (i) vision-only perception using RGB-D data, (ii) audio-only localization based on classical triangulation \cite{murray2004robotics}, and (iii) audio-visual fusion with an Extended Kalman Filter. We additionally conduct sim-to-real experiments to assess the transferability and realism of the simulated data.

% \begin{table}[!t]
% % \renewcommand{\arraystretch}{1.0}
% \centering
% \caption{\alberto{TODO}}
% \label{tab:comparison}
% \resizebox{\linewidth}{!}{%
% \begin{tabular}{c|c|c|c|c}
% \hline
% Simulator & Audio-Visual & Feature 1& Feature 2& Feature 3 \\
% \hline
% SoundSpaces &  &  &  &\xmark \\
% GWA &  &  &  &\xmark \\
% ThreeDWorld &  &  &  &\xmark \\
% Pyroomacoustics &  &  &  &\xmark \\ 
% Pyroadacoustics &  &  &  &\xmark \\
% AirSim &  &  &  &\xmark \\
% Carla &  &  &  &\xmark \\
% SoundSpaces 2.0 &  &  &  &\xmark \\
% AV-Sim (Our) & \cmark & \cmark & \cmark &\cmark \\
% \hline
% \end{tabular}%
% }
% \end{table}

\section{Audio-Visual Simulation Pipeline} 
\label{sec:simulator}

\begin{figure*}[t!]
    \centering
    \includegraphics[width=\linewidth]{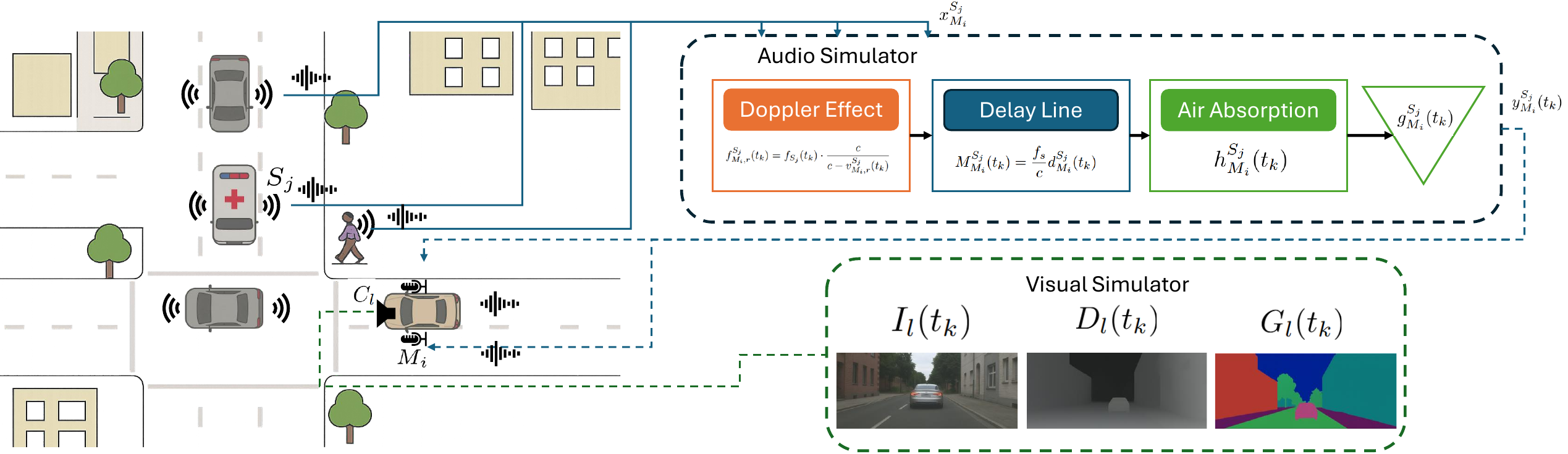}
    \caption{\small Use case scenario of AV-Sim, displaying an incoming ambulance that can be \textit{heard}, but not yet \textit{seen} by the autonomous vehicle. The visual and audio simulation modules are depicted on the right fo the figure.}
    \vspace{-1.5em}\label{fig:simulator_overview}
\end{figure*}

The audio-visual simulation pipeline we propose integrates high-fidelity visual rendering with accurate acoustic modeling to generate rich multi-modal data for autonomous systems. Visual simulations are performed using Unreal Engine 5 (UE5), offering photorealistic scenes and support for various virtual sensors, such as RGB, depth, and segmentation cameras. Complementing this, the acoustic simulation leverages a framework capable of modeling dynamic sound sources, customizable microphone arrays, and environmental conditions. Key acoustic phenomena such as the Doppler effect and air absorption are accounted for, enabling realistic simulations \icra{(see Fig. \ref{fig:simulator_overview}).}

The audio simulation component we propose significantly \icra{extends} the library proposed in \cite{damiano2022pyroadacoustics}, which simulates outdoor sound propagation. Our pipeline introduces several fundamental extensions and design modifications that significantly expand the realism and applicability of the system, particularly for autononmous driving scenarios, in particular:
\begin{itemize}
    \item \textbf{Support for Multiple Sources and Microphones}:
In contrast to the assumptions made in \cite{damiano2022pyroadacoustics}, \textit{i.e.,} a single omnidirectional sound source and fixed microphone positions, our framework generalizes to multiple, independent sound sources and microphones. In addition, we allow each sound source to emit distinct time-varying signals
%, such as vehicle engines, alarms, or speech.
    \item \textbf{Dynamic Sound Sources and Microphones}:
Our simulator explicitly supports  moving sound sources as well as moving microphones, which may follow arbitrary trajectories and exhibit time-varying velocities and orientations. 
%This capability is critical for accurately modeling realistic vehicular and robotic platforms.
    \item \textbf{Incremental Sound Propagation Computation} To enable real-time interoperability with simulators such as UE5, we implement a simulation pipeline that processes each timestep sequentially. This design supports tight synchronization with external visual rendering engines and facilitates learning procedure, such as those of reinforcement learning algorithms.
    \item \textbf{Parallelized Computation} To ensure scalability, the simulation engine is built with parallelized processing routines. This enables efficient computation across many microphones and sources, making the simulator well-suited for large-scale multi-agent acoustic scenes.
\end{itemize}
Each signal emitted by a source is processed through a modular pipeline before reaching the microphones. First, the signal undergoes a propagation delay based on the computed distance between the source and each microphone, following the delay line formulation (see Section \ref{sec:delay_line}). This delayed signal is then filtered to model air absorption and frequency-dependent attenuation using FIR filters (see Section \ref{sec:sound_abs}). Finally, the filtered signal is summed with the contributions from all other sources at the corresponding microphone location.
In the following, we detail the simulation pipeline.

\subsubsection{Preliminaries} \label{sec:preliminary}

We assume that each microphone $M_i$ is mounted on the vehicle and its position is defined with respect to the car barycenter. Let $\mathbf{p}_V^{M_i}$ be the position of microphone $M_i$ in the vehicle frame (fixed across the timesteps), and $\mathbf{R}_V^{M_i}$ its orientation. The vehicle pose in the world frame is defined by $\mathbf{p}_W^V(t_k)$ and rotation matrix $\mathbf{R}_W^V(t_k)$ at timestep $t_k$. Sound sources $S_j$ are defined in the world frame.
The position of microphone $M_i$ in the world frame is given by:
\begin{align}
    \mathbf{p}_W^{M_i}(t_k) = \mathbf{R}_W^V(t_k) \cdot \mathbf{p}_V^{M_i} + \mathbf{p}_W^V(t_k)
\end{align}
The full transformation from the source world-frame position to the local microphone frame is then:
\begin{align} \label{eq:microphone_relative}
\mathbf{p}_{M_i}^{S_j}(t_k) = (\mathbf{R}_W^{M_i}(t_k))^\top \left(\mathbf{p}_W^{S_j}(t_k) - \mathbf{p}_W^{M_i}(t_k)\right)
\end{align}
where $\mathbf{R}_W^{M_i}(t_k) = \mathbf{R}_W^V(t_k) \cdot \mathbf{R}_V^{M_i}(t_k)$.

Each source $S_j$ emits a signal $x_{S_j}(t_k)$ at step $t_k$ and similarly, each microphone receives a signal $y_{M_i}(t_k)$ at step $t_k$ from each microphone.

\subsubsection{Doppler Effect} \label{sec:doppler}
Accurately modeling the Doppler effect is essential for simulating realistic sound perception in dynamic acoustic environments. 
%, relative motion between sound sources and receivers leads to perceptible changes in frequency known as . 
Differently from \cite{damiano2022pyroadacoustics}, we reformulate the Doppler effect model with respect to the relative position of the sound source expressed in the local coordinate frame of the microphone. This allows us to model dynamic sources and microphones.

Let \(d_{M_{i}}^{S_{j}}(t_k) = \|\mathbf p_{M_{i}}^{S_{j}}(t_k)\|\) denote the distance between $S_{j}$ and $M_{i}$, and define the line-of-sight (LOS) unit vector:
\begin{align}
\hat{\mathbf u}_{M_{i}}^{S_{j}}(t_k) = \frac{\mathbf p_{M_{i}}^{S_{j}}(t_k)}{d_{M_{i}}^{S_{j}}(t_k)}
\end{align}
Similarly to the microphone position derivation in Eqn. \eqref{eq:microphone_relative}, the relative velocity can be obtained as:
\begin{align}
\mathbf v_{M_{i}}^{S_{j}}(t_k) = (\mathbf{R}_W^{M_i}(t_k))^\top (\dot{\mathbf p}_{W}^{S_{j}}(t_k) - \dot{\mathbf p}_{W}^{M_i}(t_k))
\end{align}
The radial velocity component along the LOS vector can then be otained as:
\begin{align}
\mathbf v_{M_{i}, r}^{S_{j}}(t_k) = \mathbf v_{M_{i}}^{S_{j}}(t_k) \cdot \hat{\mathbf u}_{M_{i}}^{S_{j}}(t_k),
\end{align}
Finally, given $c$, \textit{i.e.,} the speed of sound in air (typically around 343 m/s at 20°C), and the instantaneous frequency $f_{S_{j}}(t_k)$ of the signal emitted by the sound source  at time $t$, the Doppler-shifted frequency is given by:
\begin{align}
f_{M_{i}, r}^{S_{j}}(t_k) = f_{S_{j}}(t_k) \cdot \frac{c}{c - v_{M_{i}, r}^{S_{j}}(t_k)}
\end{align}
which is used to resample the source signal $S_{j}$ to match the perceived frequency at the microphone $M_{i}$.

\subsubsection{Delay Line} \label{sec:delay_line}
The delay line formulation enables alignment of signal arrivals across different microphones based on physical distances. We extend the formulation in \cite{damiano2022pyroadacoustics} to account for multiple and dynamic sources and microphones.

Following \cite{smith2010physical}, the propagation delay between $S_j$ and $M_i$ can be computed as :
\begin{align}
\tau_{M_i}^{S_j}(t) = \frac{\|\mathbf{p}_{M_i}^{S_j}(t)\|}{c},
\end{align}
which, for discretized signals becomes:
\begin{align}
M_{M_i}^{S_j}(t_k) = \frac{f_s}{c} d_{M_i}^{S_j}(t_k)
\end{align}
Hence, the dealyed signals becomes:
\begin{align}
x_{M_i}^{S_j}(t_k) = x_{S_j}\left[t_k - M_{M_i}^{S_j}(t_k)\right],
\end{align}

\icra{
\subsubsection{Reflections}
In outdoor urban environments, the ground plane represents the dominant
acoustic reflector, as it is always present regardless of the specific scene
geometry. AV-Sim models this effect via an image-source approach: for each
source-receiver pair, a secondary propagation path is computed by mirroring
the source about the road surface and tracing the reflected ray to the
receiver. 

%The additional travel distance $d = a + b$ (where $a$ and $b$ are the source-to-ground and ground-to-receiver distances, respectively) and the corresponding time delay $\tau_2$ are computed geometrically at each simulation step.

% The reflection is modeled using the spherical-wave reflection coefficient
% \cite{chessell1977propagation}
% \begin{equation}
%     Q(f,\theta,d) = R_p(f,\theta) + \bigl(1 - R_p(f,\theta)\bigr)\,F(w),
% \end{equation}
% where $R_p(f,\theta)$ is the angle and frequency dependent plane-wave
% reflection coefficient of the road surface, $\theta$ is the angle of
% incidence, and $F(w)$ is the boundary loss factor
% \begin{equation}
%     F(w) = 1 - j\sqrt{\pi}\,w\,\mathrm{erfcx}(jw),
% \end{equation}
% with numerical distance $w = \sqrt{jkd/2 \cdot w_g(\theta)}$, $k = 2\pi f/c$
% the acoustic wavenumber, and $w_g(\theta)$ a ground-impedance-dependent
% term~\cite{embleton1983effective}. The filter $Q$ is converted to a
% time-domain FIR kernel and applied as a time-varying filter to the reflected
% signal before it is summed with the direct path at the receiver.

}

\subsubsection{Sound Absorption Filter} \label{sec:sound_abs}
In \cite{damiano2022pyroadacoustics}, the attenuation due to air absorption was expressed assuming a single source and static microphones. Here, we reformulate this based on the relative position of the sound source expressed in the local coordinate frame of the microphone.

\icra{Given the propagation distance $d_{M_{i}}^{S_{j}}(t_k) = \|\mathbf{p}_{M_{i}}^{S_{j}}(t_k)\|$ 
and the pressure $p_{0, S_{j}}(f)$ at the source $S_{j}$, the pressure received 
at the microphone accounts for both spherical spreading and atmospheric absorption:
\begin{align}
p_{M_{i}}^{S_{j}}(t_k,f) = \frac{p_{0, S_{j}}(f)}{d_{M_{i}}^{S_{j}}(t_k)} \cdot 
\exp\!\left[-\frac{\alpha(f)}{2}\, d_{M_{i}}^{S_{j}}(t_k)\right],
\end{align}
where $\alpha(f) = \alpha_0(f) / (10 \log_{10} e)$ and $\alpha_0(f)$} is the absorption coefficient that depends on $T$ (air temperature), $p_s$ (atmospheric pressure) and $h_{rel}$ (relative humidity) and frequency, and is computed as in \cite{iso_sound}.
The pressure computation is used to implement a FIR filter with response $h_{M_i}^{S_j}(t_k)$ to filter the source signal according to \cite{damiano2022pyroadacoustics}.

\subsection{Audio Simulation Pipeline} \label{sec:audio_pipeline}

% Given the propagation distance expressed in the microphone frame \(d_{M_{i}}^{S_{j}}(t_k) = \|\mathbf p_{M_{i}}^{S_{j}}(t_k)\|\) and the pressure $p_{0, S_{j}}$ at the source $S_{j}$, the pressure received at the microphone is:

% Then, the pressure attenuation and level are:
% \begin{align}
% p_{M_{i}}^{S_{j}}(t_k,f) = p_{0, S_{j}}(f) \cdot \exp\left[-\frac{1}{2} \alpha(f) d_{M_{i}}^{S_{j}}(t_k)\right],
% \end{align}
% where 
% \begin{align}
% \alpha (f) = \frac{\alpha_0(f)}{10 \log_{10} e}
% \end{align}
% and $\alpha_0(f)$ is the absorption coefficient that depends on $T$ (air temperature), $p_s$ (atmospheric pressure) and $h_{rel}$ (relative humidity) and frequency, and is computed as in \cite{iso_sound}.
% The pressure computation is used to implement a FIR filter with response $h_{M_i}^{S_j}(t_k)$ to filter the source signal according to \cite{damiano2022pyroadacoustics}.

\subsubsection{Overall Received Signal Computation} \label{sec:overall}

We adopt the principle of superposition to model the signal received at each microphone when multiple sound sources are present. 

The signal \(y_{M_i}(t_k)\) received at microphone \(M_i\) from \(N_S\) sources \(S_j\) is the sum of each contribution:
\[
y_{M_i}(t_k) = \sum_{j=1}^{N_S} y_{M_i}^{S_j}(t_k)
\]

Each term \(y_{M_i}^{S_j}(t_k)\) represents the contribution of source \(S_j\) to microphone \(M_i\), including direct and ground-reflected propagation paths. For each path, the emitted signal is resampled according to the Doppler-shifted frequency \(f_{M_i,r}^{S_j}(t_k)\) (Section \ref{sec:doppler}), then delayed and attenuated according to the corresponding path length (Sections \ref{sec:delay_line} and \ref{sec:sound_abs}):
\begin{align} \label{eq:final_signal}
y_{M_i}^{S_j}(t_k) = \sum_{\ell\in\{d,r\}} g_{M_i,\ell}^{S_j}(t_k) \, x_{M_i,\ell}^{S_j}\left[t_k - M_{M_i,\ell}^{S_j}(t_k)\right]
\end{align}

\noindent with \(\ell=d\) denotes the direct path and \(\ell=r\) the reflected path, and \(g_{M_i,\ell}^{S_j}(t_k)=\frac{1}{d_{M_i,\ell}^{S_j}(t_k)}h_{M_i,\ell}^{S_j}(t_k)\) is the gain term including air absorption and reflection filtering.

\subsection{Visual Simulation Pipeline}

The visual simulation pipeline is implemented using UE5, which enables for the generation of photorealistic visual information.

At every timestep $t_k$, the simulator renders visual data from a configurable array of virtual cameras \( \{C_l\} \), each rigidly mounted on the vehicle $V$. The extrinsic calibration of each camera is specified by a fixed transformation \( \mathbf{T}^{C_l}_{V} \in SE(3) \), which expresses the pose of the camera with respect to the vehicle frame. The global pose of camera \( C_l \) at step \( t_k \) is then computed by composition:
\[
\mathbf{T}^{C_l}_{W}(t_k) = \mathbf{T}^{C_l}_{V} \cdot \mathbf{T}^{V}_{W}(t_k)
\]
where \( \mathbf{T}^{V}_{W}(t_k) \) denotes the vehicle pose with respect to the world frame \( W \).

For each camera \( C_l \), the simulator produces three temporally aligned visual outputs: the RGB image \( I_l(t_k) \), the depth image \( D_l(t_k) \), and the semantic segmentation image \( G_l(t_k) \). These outputs reflect the scene observed from the pose \( \mathbf{T}^{C_l}_{W}(t_k) \) and are rendered using custom-defined intrinsic parameters (\textit{e.g.}, focal length, principal point) and resolution settings for each modality.

In addition to camera modeling, the simulator provides ground-truth transformations for all the acoustic elements introduced in Section \ref{sec:audio_pipeline} \textit{i.e.,} \( \mathbf{T}^{S_j}_{W}(t_k) \) for \( S_j \), and \( \mathbf{T}^{M_i}_{V} \) for each microphone \( M_i \) mounted on the vehicle.

\subsection{Audio-Visual Synchronization and Configurability}

The simulator ensures \textit{simulation-step--level synchronization} between the audio and visual simulation pipelines. At each timestep \( n \), all perceptual data, including RGB images \( I_l(t_k) \), depth images \( D_l(t_k) \), segmentation maps \( G_l(t_k) \), microphone signals, and ground-truth poses, are generated from a shared scene configuration, ensuring temporal coherence and consistency. \icra{Note that, this does not prevent the user from simulating asynchronous acquisitions: it is straightforward to introduce either a fixed or a randomized delay on one or more synchronized streams before feeding them to the downstream processing pipeline.}

As highlighted in Section \ref{sec:audio_pipeline}, the audio simulation is performed incrementally. For each microphone \( M_i \), the received signal is computed as the superposition of all source contributions \( x_{S_j} \), according to Eqn.\eqref{eq:final_signal}. All quantities are computed using the current spatial configuration defined by \( \mathbf{T}^{S_j}_{W}(t_k) \) and \( \mathbf{T}^{M_i}_{W}(t_k) \).

Simultaneously, for each camera \( C_l \), the simulator renders the visual outputs \( I_l(t_k) \), \( D_l(t_k) \), and \( G_l(t_k) \), based on the pose \( \mathbf{T}^{C_k}_{W}(t_k) \). The joint step-wise simulation ensures that audio and visual outputs are spatiotemporally consistent.
%, a critical requirement for learning-based applications involving sensor fusion or multi-modal policy training.

The system is fully configurable. The number of sound sources \( S_j \), microphones \( M_i \), and cameras \( C_l \) can be independently defined. Each sound source can emit arbitrary user-defined waveforms and follow any predefined trajectory. Microphones can be mounted at arbitrary positions on the vehicle via \( \mathbf{T}^{M_i}_{V} \), and camera poses \( \mathbf{T}^{C_k}_{V} \) may be freely specified. Cameras also support user-defined intrinsics and per-modality resolution settings for \( I_l \), \( D_l \), and \( G_l \). The simulation environment itself can be any UE5 world, whether synthetic or scanned, supporting a broad spectrum of use cases.

%This level of configurability allows to replicate realistic scenarios with physical plausibility, generate datasets tailored to specific sensor configurations, and conduct controlled experiments across perception, navigation, and learning domains.

\subsection{Implementation Details}

For the implementation of the simulator, we decided to employ UE5 as our graphical engine.
% due to its photorealistic rendering capabilities. 
%UE5 not only provides a powerful open-source platform for creating highly realistic visual environments, but offers the flexibility to implement classes in various programming languages, \textit{i.e.,} C++ and Blueprint, enabling the possibility to obtain all the information of the simulator at code level. 
% Inspired by AirSim's \cite{shah2018airsim} \textcolor{red}{Gabriele: do we need to mention Airsim?} modular architecture
More specifically, we implemented a custom UE5 plugin\footnotemark[3]~that can be seamlessly integrated into custom projects. The plugin exposes a comprehensive Python API for multi-sensor data streaming, supporting not only visual information (RGB, depth, and segmentation) but also positioning and point cloud data from simulated GPS and LiDAR sensors. Moreover, we implement methods to dynamically manipulate meshes and actors within the UE5 environment, which enables the possibility to develop and test control algorithms.

The visual simulation module is then integrated with a custom component for audio processing. More specifically, we developed \texttt{lisa\_audio}\footnotemark[3]~\footnotetext[3]{Code available upon request: contact the corresponding author via mail or use \href{https://docs.google.com/forms/d/e/1FAIpQLSccIcTUL_Da4cui0shihoYUB6HY8kVY138mNkGqgi-bpjXYSw/viewform}{this Google Form}.}, a Python library specifically designed for physics-based audio rendering. The library dynamically simulates sound propagation and operates as a standalone component that only requires objects position to compute audio propagation. It is important to highlight that this decoupled architecture makes \texttt{lisa\_audio} portable across different simulation platforms.
% while maintaining synchronization with visual elements.\textbf{}data from the rendering engine. by computing the relative positions of sources and microphones within the environment
% More specifically, we implemented a Python library called \texttt{lisa\_audio}\footnotemark[3]~\footnotetext{Source code will be available upon acceptance.}which is specifically designed to manage audio rendering. This library allows us to render sound sources and control their movements with a high degree of accuracy, overcoming the constraints posed by Unreal Engine's native audio capabilities.}

\subsection{Rendering Performance}

The simulator demonstrates scalable performance across both visual and audio rendering pipelines. For visual sensors, frame rates vary predictably with resolution. As reported in Table \ref{tab:rendering}, the three cameras achieve about 40 Hz at $224\times224$ resolution when operating individually, decreasing to 16 Hz at $1920\times1080$. When all three cameras operate simultaneously, the system is able to maintain 21 Hz at $224\times244$ thanks to the parallelized rendering. 
On the other hand, audio processing is faster than video rendering, and exhibits linear computational scaling. More specifically, a 2-microphone configuration achieves 182 Hz, halving to 91 Hz with 4 microphones and 45 Hz with 8 microphones. Similarly, each additional sound source linearly reduces performance, as does the air absorption filter. 

\begin{table}[h!]
\renewcommand{\arraystretch}{1.3}
\centering
\resizebox{\columnwidth}{!}{
\begin{tabular}{|l|c|c|c|c|c|}
\hline
\textbf{Sensor / Resolution} & \textbf{224×224} & \textbf{640×480} & \textbf{800×600} & \textbf{1280×720} & \textbf{1920×1080} \\
\hline
RGB Camera & 38 Hz & 34 Hz & 32 Hz & 25 Hz & 16 Hz \\
Segmentation Camera & 39 Hz & 36 Hz & 35 Hz & 32 Hz & 25 Hz \\
Depth Camera & 40 Hz & 34 Hz & 32 Hz & 25 Hz & 16 Hz \\
\hline
\end{tabular}}
\caption{\small Frame rates for different sensor types at various resolutions.}
\vspace{-1em}
\label{tab:rendering}
\end{table}

% It is important to highlight that this benchmark is qualitative since it is dependent on the hardware configuration in which the simulator is installed. These performance have been achieved on a laptop with a processor Intel Core i7-13650HX, 32GM of RAM, and a GPU RTX 4060 with 6GB of VRAM.
%It is important to highlight that the reported performance benchmarks should be interpreted as qualitative indicators rather than absolute values, as they are inherently dependent on the host hardware configuration.
All measurements were conducted on a consumer-grade laptop equipped with an Intel Core i7-13650HX processor, 32GB of DDR5 RAM, and an NVIDIA GeForce RTX 4060 GPU (6GB GDDR6 VRAM). 
% These benchmarks demonstrate the system's capability to balance fidelity and performance for real-time autonomous vehicle testing scenarios.

% The GPS sensor operates independently and can achieve 120 Hz. 

% \textcolor{orange}{A 224x224 tutte e tre le telecamere insieme vanno a 21 FPS. Invece il GPS da solo va a 120 Hz. }

% \textcolor{orange}{Nella parte audio il costo computazionale scala linearmente con l'aggiunta di microfoni. Con un coppia di microfoni siamo sui 182Hz, che scendono a 91Hz con 4 microfoni, fino ad arrivare a 45Hz con 8 microfoni. Anche il filtro di assorbimento dell'aria ha un costo che dimezza gli FPS. Infine stessa cosa vale per le sorgenti, si scala linearmente per ogni sorgente aggiunta.}
\section{Evaluation and Use Case Definition} \label{sec:experiments}

%%%%%%%%%% SHORTED INTRODUCTION %%%%%%%%%%%%
The experiments have two complementary objectives. First, we use an approaching emergency vehicle as a case study to demonstrate AV-Sim's flexibility in modeling challenging urban conditions such as occlusions, dynamic obstacles, non-ideal weather conditions and complex acoustic conditions. The simulated vehicle is equipped with four omnidirectional microphones and a front-facing RGB-D camera. \icra{The microphones are mounted at the vehicle's corners, displaced with respect to the vehicle's center 2~m in the longitudinal direction and 1~m in the lateral direction, while the camera is mounted at the vehicle's center, positioned 1.5~m in the longitudinal direction and 1~m above the ground.}

\icra{Second, we assess the realism of the simulated acoustic data through a sim-to-real experiment. Audio representations learned exclusively from AV-Sim are transferred to real-world recordings and evaluated on multiple perception tasks.}

In the following, we first describe the localization modules used as baselines and the evaluation metrics, then we present the simulated use cases and the sim-to-real validation.

%%%%%%%%%%%% ORIGINAL INTRODUCTION %%%%%%%%%%%%
% The experimental campaign is designed to address the object localization problem for an approaching emergency vehicle in a simulated urban environment, leveraging the developed simulator to replicate real-world challenges such as occlusions, dynamic obstacles, non-ideal weather conditions and complex acoustic conditions. The setup features a vehicle equipped with a multi-sensor array: four omnidirectional microphones placed at the vehicle’s corners capture spatial audio for time-difference-of-arrival and spectral analysis, while a front-facing RGB-D camera provides synchronized color and depth data for object detection and tracking. 

% In the following, we describe the localization modules employed, and then the metrics and the use cases considered.
% \katerina{Finally, we validate the realism of the acoustic simulation with a sim-to-real experiment, in which representations learned on AV-Sim audio are evaluated on real recordings.}

\subsection{Object Localization Modules}
\begin{figure}[t]
    \centering
    \includegraphics[width=\columnwidth]{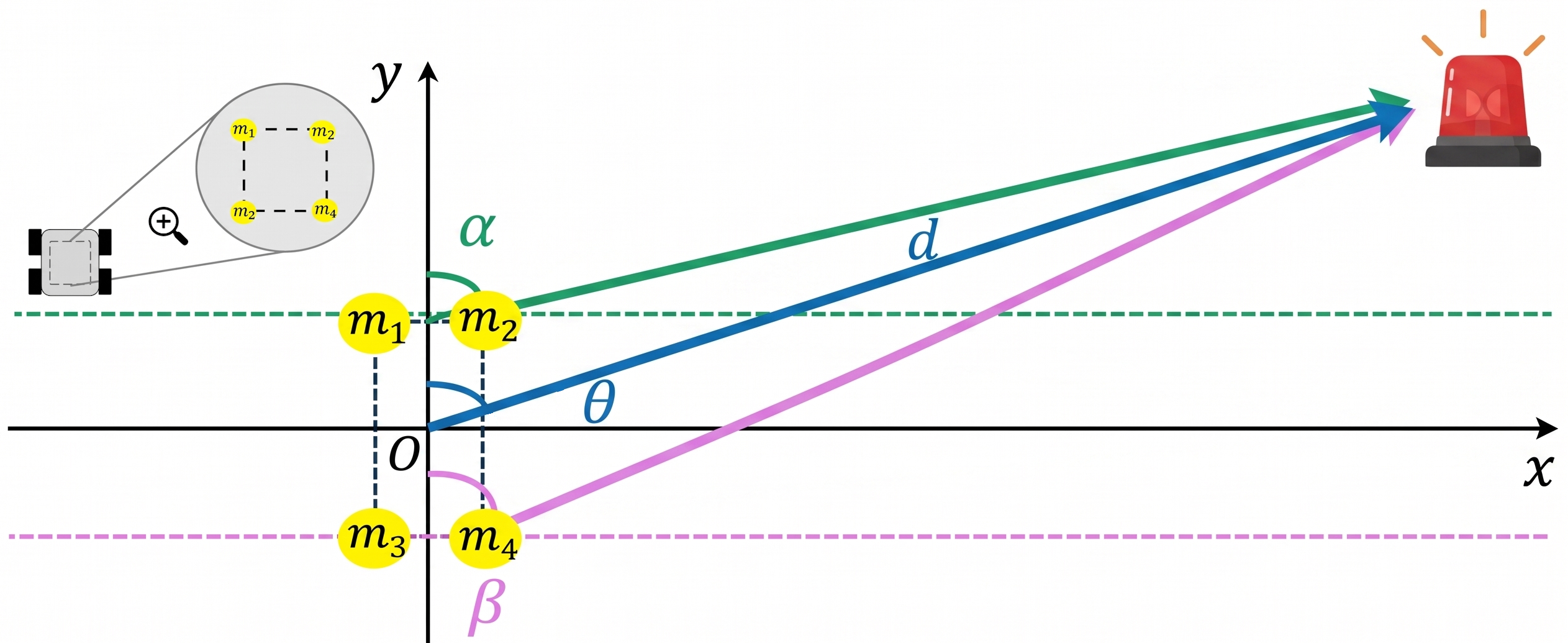}
    \caption{\small The figure reports the angle $\alpha$ and $\beta$ between the sound source and the front microphones of the vehicle,  $m_1, m_2$, and the rear microphones $m_3,m_4$, respectively.}
    \vspace{-1.5em}
    \label{fig:azimuths}
\end{figure}

%%%%%%%%%% SHORTED AUDIO-ONLY VERSION %%%%%%%%%%%%
\noindent \textbf{Audio-Only Localization -}
The audio-only pipeline first detects the target sound and then estimates its direction of arrival on the horizon plane and its distance from the vehicle. The microphone configuration and localization parameters are shown in Figure \ref{fig:azimuths}.
Target presence is detected using the Zero Crossing Rate (ZCR) and a threshold-based model, following its use in related detection and pitch-estimation tasks \cite{dobre2015low,marchegiani2018learning}. After detection, a cross-correlation-based approach, similar to the one initially proposed in \cite{valin2003robust} and \cite{murray2004robotics}, estimates the Interaural Time Differences (ITDs) between microphone pairs, providing the angles $\alpha$ and $\beta$ shown in Figure \ref{fig:azimuths}. Since ITDs alone cannot distinguish whether the source is in front of or behind the vehicle, the Interaural Level Differences between the corresponding stereo pairs are used to resolve this mirror effect \cite{argentieri2015survey}. The source angle \icra{$\theta$} and distance $d$ are then obtained geometrically.

\noindent \textbf{Visual-Only Localization -}
The visual localization module is implemented using information from the RGB-D camera, which provides RGB and depth images. 

To detect the ambulance, we employ YOLOv8 and, specifically, the implementation from Ultralytics\cite{yolov8}, which can detect a wide variety of objects, including vehicles like ambulances.

The pipeline for ambulance localization consists of the following steps:

\begin{itemize}
    \item \textbf{Ambulance Detection}: The RGB image is fed into YOLOv8, which identifies objects in the frame and provides the corresponding bounding box (BB).
    \item \textbf{Centroid Calculation}: The centroid of the BB is calculated as the geometric center of the detected ambulance.
    \item \textbf{Angle Determination}: Using the camera's intrinsic parameters and its field of view (FOV), the relative angle between the bounding box and the camera's central axis are determined by mapping the centroid's pixel coordinates in the image to angular coordinates relative to the camera (FOV is used to obtain the angular width and height of the image).
    \item \textbf{Distance Calculation}: To estimate the distance to the ambulance, the bounding box is projected onto the depth image. The depth values within the bounding box are averaged to calculate the distance between the camera and the detected object. 
    %By using the bounding box projection, we ensure that only the relevant region's depth values are considered, reducing potential noise.
    \item \textbf{Pose Determination}: With the angle and distance data the ambulance's position in the 3D-world with respect to the camera's reference system is computed.
\end{itemize}

\noindent \textbf{Audio-Visual Localization -}
Audio and visual data offer complementary advantages for object localization. Microphones provide omnidirectional (\textit{i.e.,} 360°) coverage, detecting sounds like ambulance sirens even outside the camera’s field of view or behind obstacles, but \changes{the quality of the incoming target acoustic signal is affected by the presence of noise, which, in urban settings, might be copious}. Conversely, cameras deliver precise spatial localization within their FOV but fail under occlusions or poor lighting.

Consequently, neither source alone can guarantee a consistently accurate localization under varying conditions. To overcome these limitations, we fuse both modalities using an Extended Kalman Filter to estimate the position of the ambulance.
To set the measurement covariance matrix $R$, rather than using fixed values, we dynamically adjust its values to reflect real-time confidence in each modality:
\begin{itemize}
    \item \textbf{Audio Covariance Adjustment}: We scale the covariance linearly according to the signal-to-noise ratio (SNR) and to the angular deviation from the microphone array (e.g., azimuthal position relative to the array).
    \item \textbf{Visual Covariance Adjustment}: The visual covariance is proportional to the reciprocal of the confidence score from YOLOv8’s object detector.  
\end{itemize}

%\noindent By dynamically scaling $R$ based on these modality-specific heuristics, the EKF automatically prioritizes the most reliable measurements, and outputs the estimated pose for the object to localize.

\subsection{Evaluation Metrics}
To quantify localization accuracy, we employ the Root Mean Square Error (RMSE), computed as $\sqrt{\frac{1}{N} \sum_{i=1}^{N} \left\| \hat{\mathbf{x}}_i - \mathbf{x}_i \right\|^2},$
% \begin{equation}
% \text{RMSE} = \sqrt{\frac{1}{N} \sum_{i=1}^{N} \left\| \hat{\mathbf{x}}_i - \mathbf{x}_i \right\|^2},
% \end{equation}
where $\hat{\mathbf{x}}_i$ and $\mathbf{x}_i$ represent the estimated and ground-truth positions of the ambulance at timestep 
$i$, respectively, and $N$ is the total number of samples. The RMSE is evaluated along the entire trajectory and aggregated across multiple runs of the same trajectory to account for variability. In our results, we report both the mean RMSE $\mu$ and its standard deviation $\sigma$.

\subsection{Use cases}

To thoroughly evaluate the robustness of the audio-visual fusion system, we designed four distinct experimental scenarios that progressively introduce real-world challenges. These scenarios demonstrate both the flexibility of our simulator in modeling complex urban conditions and the necessity of multi-modal fusion, since neither audio nor vision alone suffices under all operating conditions. 

As previously described, all the use cases includes the stationary vehicle equipped with the multi-sensor array and positioned at an intersection. A simulated ambulance acts as the target source, following predefined trajectories, and emitting a siren.

The ambulance approaches the intersection along two representative trajectories: (i) a \textit{straight-line path} at velocities of 20, 40, and 60~km/h, and (ii) a \textit{curved path} (simulating turning maneuvers) at 20 and 40~km/h. Scenarios range from ideal nominal cases to adverse environments with dynamic obstructions, poor visibility, and acoustic interference, systematically validating performance degradation across sensor modalities. For a visual overview of scenarios and experiments, please refer to the attached video.

\noindent \textbf{Nominal Conditions}
This baseline scenario features an unobstructed view of the ambulance approaching the intersection along both straight and curved trajectories, with no background noise or dynamic agents. The ambulance remains within the camera's FOV throughout, and the scene contains only the ego-vehicle and the target ambulance. 
%This establishes upper-bound performance under ideal conditions for all tested velocities.

\noindent \textbf{Dynamic Obstructions}
We introduce urban clutter: pedestrians crossing the street and non-emergency vehicles approaching the intersection. These elements may visually occlude the ambulance during both straight and curved approaches\icra{, and also introduce acoustic interference, since we attached an engine sound to the non-emergency vehicle.}
%This scenario tests the system's ability to maintain tracking despite transient sensory degradation.

\noindent \textbf{Non-ideal Visual Conditions}
We simulate two weather effects: (i) the fog that limits visibility range, making the ambulance detectable only at reduced distances, and (ii) the snow that introduces depth-sensing artifacts when flakes fall within the ambulance's bounding box, corrupting distance estimates.
%These conditions stress-test the vision subsystem while emphasizing the compensatory role of audio cues.

\noindent \textbf{Non-ideal Acoustic Conditions}
We add traffic background noise at a signal-to-noise ratio of 20~dB relative to the ambulance siren. This mimics urban environments where competing sound sources (e.g., engines, horns) challenge audio-based localization. \icra{Note that the simulator scales in \textit{average} the background noise, consequently, the SNR is not constant along the trajectory, resulting in a dynamic and spatially varying acoustic environment.}
%forcing greater reliance on visual measurements when acoustic reliability drops.
\begin{table}[t]
\centering
\caption{\small Mean ($\mu$) and Variance ($\sigma$) in meters for various trajectories in audio challenging conditions (SNR=20).}
\label{tab:snr}
\resizebox{\columnwidth}{!}{
\begin{tabular}{c|c|c|c|c|c|c|}
\cline{2-7}
& \multicolumn{2}{c|}{\textbf{Visual-Only}} & \multicolumn{2}{c|}{\textbf{Audio-Only}} & \multicolumn{2}{c|}{\textbf{Audio-Visual}} \\
\textbf{Trajectory} & $\mu$ & $\sigma$ & $\mu$ & $\sigma$ & $\mu$ & $\sigma$ \\
\hline
\icra{Straight} 20 km/h         & $0.87$ & $0.47$ & $1.86$ & $2.74$ & $\mathbf{0.78}$ & $\mathbf{0.45}$ \\
\icra{Straight} 40 km/h         & $0.87$ & $0.49$ & $2.47$ & $2.49$ & $\mathbf{0.87}$ & $\mathbf{0.45}$ \\
\icra{Straight} 60 km/h         & $0.89$ & $0.51$ & $3.04$ & $4.67$ & $\mathbf{0.70}$ & $\mathbf{0.38}$ \\
Turn 20 km/h       & $1.39$ & $1.05$ & $4.57$ & $7.05$ & $\mathbf{1.29}$ & $\mathbf{0.67}$ \\
Turn 40 km/h       & $\mathbf{1.49}$ & $\mathbf{1.46}$ & $14.99$ & $18.55$ & $2.92$ & $3.53$ \\
\hline
\end{tabular}}
\vspace{-1.5em}
\end{table}

\katerina{
\subsection{Sim-to-Real Validation of the Acoustic Pipeline} \label{sec:sim2real}
 
To validate the audio generation of AV-Sim, we perform a sim-to-real experiment using the real dataset introduced in \cite{vinciguerra2026predictive}. This dataset was acquired with a static ego-vehicle equipped with a roof-mounted circular array of 8 microphones sampled at 48\,kHz and positioned at a T-junction, where vehicles approach along the crossing road. It contains 6{,}827 labeled one-second frames (5{,}458 for training, 1{,}369 for validation), annotated for three classification tasks: direction of arrival (\textit{left, front, right, none, both}), vehicle count (0, 1, 2), and vehicle type (\textit{car, van, car+van, none}).
 
\begin{table}[t]
\centering
\caption{\small Mean ($\mu$) and Variance ($\sigma$) in meters for various trajectories in nominal conditions.}
\label{tab:nominal}
\resizebox{\columnwidth}{!}{
\begin{tabular}{c|c|c|c|c|c|c|}
\cline{2-7}
& \multicolumn{2}{c|}{\textbf{Visual-Only}} & \multicolumn{2}{c|}{\textbf{Audio-Only}} & \multicolumn{2}{c|}{\textbf{Audio-Visual}} \\
\textbf{Trajectory} & $\mu$ & $\sigma$ & $\mu$ & $\sigma$ & $\mu$ & $\sigma$ \\
\hline
\icra{Straight} 20 km/h         & $0.87$ & $0.48$ & $1.56$ & $1.84$ & $\mathbf{0.57}$ & $\mathbf{0.26}$ \\
\icra{Straight} 40 km/h         & $0.87$ & $0.50$ & $1.97$ & $1.96$ & $\mathbf{0.76}$ & $\mathbf{0.45}$ \\
\icra{Straight} 60 km/h         & $\mathbf{0.87}$ & $\mathbf{0.49}$ & $2.44$ & $2.54$ & $1.04$ & $0.50$ \\
Turn 20 km/h         & $1.39$ & $1.04$ & $2.99$ & $3.59$ & $\mathbf{1.02}$ & $\mathbf{0.63}$ \\
Turn 40 km/h         & $1.56$ & $1.50$ & $3.31$ & $3.40$ & $\mathbf{1.55}$ & $\mathbf{1.14}$ \\
\hline
\end{tabular}}
\vspace{-1.0em}
\end{table}
\begin{table}[t]
\centering
\caption{\small Mean ($\mu$) and Variance ($\sigma$) in meters for various trajectories with dynamic obstacles.}
\label{tab:obstacles}
\resizebox{\columnwidth}{!}{
\begin{tabular}{c|c|c|c|c|c|c|}
\cline{2-7}
& \multicolumn{2}{c|}{\textbf{Visual-Only}} & \multicolumn{2}{c|}{\textbf{Audio-Only}} & \multicolumn{2}{c|}{\textbf{Audio-Visual}} \\
\textbf{Trajectory} & $\mu$ & $\sigma$ & $\mu$ & $\sigma$ & $\mu$ & $\sigma$ \\
\hline
\icra{Straight} 20 km/h         & $1.73$ & $2.42$ & $1.83$ & $2.63$ & $\mathbf{0.90}$ & $\mathbf{0.71}$ \\
\icra{Straight} 40 km/h         & $1.58$ & $1.86$ & $2.13$ & $2.33$ & $\mathbf{0.90}$ & $\mathbf{0.63}$ \\
\icra{Straight} 60 km/h         & $1.59$ & $2.15$ & $2.93$ & $3.95$ & $\mathbf{1.03}$ & $\mathbf{0.71}$ \\
Turn 20 km/h       & $2.55$ & $3.71$ & $3.22$ & $3.75$ & $\mathbf{1.34}$ & $\mathbf{1.12}$ \\
Turn 40 km/h       & $2.42$ & $3.37$ & $3.42$ & $3.33$ & $\mathbf{1.89}$ & $\mathbf{1.09}$ \\
\hline
\end{tabular}}
\vspace{-2.0em}
\end{table}
\begin{table}[t]
\centering
\caption{\small Mean ($\mu$) and Variance ($\sigma$) in meters for various trajectories in visual challenging conditions (Fog).}
\label{tab:fog}
\resizebox{\columnwidth}{!}{
\begin{tabular}{c|c|c|c|c|c|c|}
\cline{2-7}
& \multicolumn{2}{c|}{\textbf{Visual-Only}} & \multicolumn{2}{c|}{\textbf{Audio-Only}} & \multicolumn{2}{c|}{\textbf{Audio-Visual}} \\
\textbf{Trajectory} & $\mu$ & $\sigma$ & $\mu$ & $\sigma$ & $\mu$ & $\sigma$ \\
\hline
\icra{Straight} 20 km/h         & 6.98 & 6.62 & 1.85 & 2.89 & $\mathbf{0.74}$ & $\mathbf{0.37}$ \\
\icra{Straight} 40 km/h         & 6.36 & 6.32 & 1.89 & 2.10 & $\mathbf{1.11}$ & $\mathbf{0.73}$ \\
\icra{Straight} 60 km/h         & 5.44 & 5.96 & 3.35 & 5.36 & $\mathbf{1.56}$ & $\mathbf{1.13}$ \\
Turn 20 km/h       & 7.69 & 6.83 & 3.45 & 3.88 & $\mathbf{1.01}$ & $\mathbf{0.65}$ \\
Turn 40 km/h       & 10.09 & 9.33 & 4.64 & 6.10 & $\mathbf{3.36}$ & $\mathbf{1.94}$ \\
\hline
\end{tabular}}
\end{table}
\begin{table}[t]
\centering
\caption{\small Mean ($\mu$) and Variance ($\sigma$) in meters for various trajectories in visual challenging conditions (Snow).}
\label{tab:snow}
\resizebox{\columnwidth}{!}{
\begin{tabular}{c|c|c|c|c|c|c|}
\cline{2-7}
& \multicolumn{2}{c|}{\textbf{Visual-Only}} & \multicolumn{2}{c|}{\textbf{Audio-Only}} & \multicolumn{2}{c|}{\textbf{Audio-Visual}} \\
\textbf{Trajectory} & $\mu$ & $\sigma$ & $\mu$ & $\sigma$ & $\mu$ & $\sigma$ \\
\hline
\icra{Straight} 20 km/h         & $2.14$ & $1.80$ & $1.80$ & $2.35$ & $\mathbf{0.86}$ & $\mathbf{0.43}$ \\
\icra{Straight} 40 km/h         & $2.13$ & $1.56$ & $2.11$ & $2.16$ & $\mathbf{1.12}$ & $\mathbf{0.70}$ \\
\icra{Straight} 60 km/h         & $1.95$ & $1.42$ & $2.95$ & $4.56$ & $\mathbf{1.21}$ & $\mathbf{0.70}$ \\
Turn 20 km/h       & $3.52$ & $3.10$ & $3.30$ & $3.76$ & $\mathbf{1.29}$ & $\mathbf{0.79}$ \\
Turn 40 km/h       & $4.20$ & $4.16$ & $3.35$ & $3.46$ & $\mathbf{2.51}$ & $\mathbf{1.57}$ \\
\hline
\end{tabular}}
\vspace{-2.0em}
\end{table}

We then reproduce in AV-Sim the same junction geometry, microphone-array layout, and vehicle types used in the real campaign (two cars and two vans). Source waveforms are extracted from real single-vehicle pass-bys; each simulated trajectory runs at the measured speed of its source segment, preserving the coupling between engine regime and motion, and absolute source levels are identified from reference recordings at known distance and speed. All the propagation effects of Section \ref{sec:audio_pipeline} are enabled. The resulting dataset contains 33{,}333 labeled one-second frames: 18{,}088 from 1{,}280 single-vehicle scenarios (8 trajectory families $\times$ 5 speed profiles $\times$ 4 lateral distances, for each vehicle), 12{,}888 from 880 two-vehicle scenarios, crossings and convoy or side-by-side formations, including car-car, van-van, car-van pairs, and 2{,}357 frames from 120 vehicle-free scenes, in which synthetic ambience sources (bird calls, wind, rain) are propagated through the same pipeline. Half of the vehicle scenarios additionally embed a real, vehicle-free ambience bed recorded by the same array.
 
We then re-implement the two-stage model of \cite{vinciguerra2026predictive}: a 1D convolutional encoder pre-trained with a self-supervised latent temporal-prediction objective directly on the raw 8-channel waveforms, followed by a bidirectional LSTM probe with three classification heads. In our configuration, the encoder is pre-trained exclusively on the simulated dataset, so that no real vehicle signature is observed during pre-training; the probe is then using the real-world training set with the encoder frozen, following the protocol of \cite{vinciguerra2026predictive}.

\begin{figure}[t]
    \centering
    \includegraphics[width=\columnwidth]{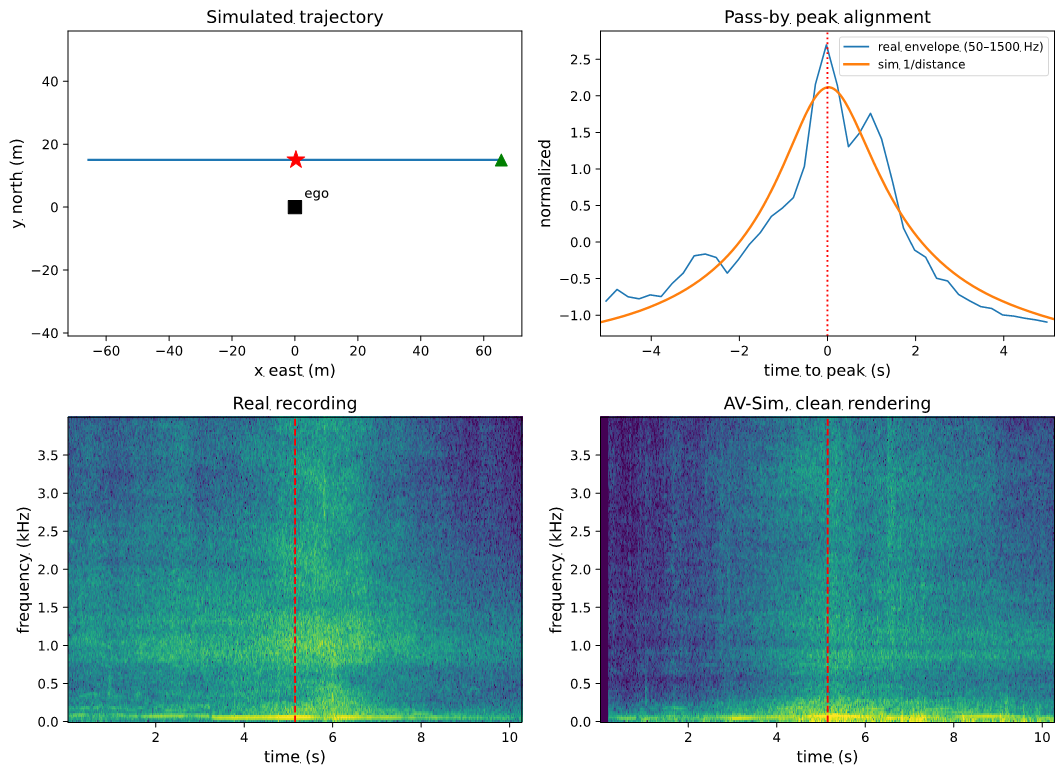}
    \caption{\small \icra{Simulated vs. real audio for a van passing by at the T-junction. Top: simulated trajectory relative to the ego-vehicle (closest point of approach marked by a red star), and energy envelope of the real recording (50-1500 Hz) against the $1/\mathrm{distance}$ profile of the simulated trajectory, both centered on the pass-by peak (dotted line). Bottom: spectrograms of the real recording and of the clean AV-Sim rendering (one microphone of the array, shared color scale); the dashed line marks the pass-by peak.}}
    \label{fig:sim2real}
    \vspace{-1.0em}
\end{figure}
}

\section{Discussion}

The experimental results demonstrate that fusing audio and visual data significantly improves localization robustness compared to relying on either modality alone. This shows the potential of audio-visual algorithms in advancing autonomous vehicle perception, not only in nominal conditions (Table \ref{tab:nominal}), but especially in safety-critical scenarios where multi-modal redundancy is essential. Clearly, developing and testing such algorithms requires a suitable simulator capable of replicating the complex conditions of the real world, and this is where the value of our simulator emerges.

Thanks to AV-Sim, we could deploy the audio-visual localization algorithm in environments with dynamic obstacles, where the benefits of fusion became even more apparent. In Table \ref{tab:obstacles} we show that while (i) visual detection suffers from occlusions resulting in errors increasing up to 100\%, and \icra{(ii) audio detection is affected by the presence of other sound sources,} the multi-modal system maintains stable performance by dynamically weighting the more reliable sensor. Moreover, we were able to simulate visually and acoustically challenging scenarios. In heavy fog (Table \ref{tab:fog}) and snow conditions (Table \ref{tab:snow}), where camera-based detection failed at longer distances (5.44-10.09m error range), the audio component is able to preserve system functionality. On the other hand, acoustically noisy conditions revealed that even with significant background interference (Table \ref{tab:snr}), the visual measurements prevented the failures observed in audio-only localization, particularly during high-speed turns where Doppler effects and noise severely degrade the performance of the auditory perception module.

Overall, the experimental results demonstrate that audio-visual fusion is essential for reliable emergency vehicle localization in urban environments. While unimodal systems show critical vulnerabilities in challenging conditions, the fused approach maintains robustness by leveraging complementary sensor strengths.
Moreover, it is important to highlight that AV-Sim played a crucial role in recreating these diverse challenging conditions, providing researchers with a powerful tool to explore and optimize audio-visual fusion approaches for enhancing vehicle perception and autonomy. 

\katerina{The sim-to-real results of Section \ref{sec:sim2real} are compared in Table \ref{tab:sim2real}. We note that the sim-to-real configuration performs as well as with its real-to-real counterpart, i.e., the same pipeline trained from scratch entirely on the real audio data. Pre-training on AV-Sim audio retains most of the performance on all three tasks, with gaps of 1.4 points in direction, 1.9 in count, and 2.2 in type accuracy. Figure \ref{fig:sim2real} complements this result qualitatively: the simulated signals reproduce the time-frequency structure and the pass-by envelope of the corresponding real recordings. 

This experiment further indicates that the acoustic pipeline is accurate enough for representations learning on simulated audio alone to transfer to real recordings with marginal loss.}
 
\begin{table}[t]
\renewcommand{\arraystretch}{1.3}
\centering
\icra{
\caption{\small \icra{Sim-to-real transfer: Accuracy (\%) on the real validation set of \cite{vinciguerra2026predictive}, for the same frozen-encoder pipeline trained respectively with AV-Sim and real data.}}
\label{tab:sim2real}
\begin{tabular}{l|c|c|c}
\hline
\textbf{Pre-training audio} & \textbf{Direction} & \textbf{Count} & \textbf{Type} \\
\hline
Real-to-real \cite{vinciguerra2026predictive} & 79.9 & 94.1 & 93.2 \\
Sim-to-real (AV-Sim) & 78.5 & 92.2 & 91.0 \\
\hline
% $\Delta$ & $-1.4$ & $-1.9$ & $-2.2$ \\
% \hline
\end{tabular}
}
\vspace{-2em}
\end{table}

\section{Conclusion} \label{sec:conclusion}
%%%%%%%%%% SHORTED CONCLUSION %%%%%%%%%%%%
In this article we presented AV-Sim, a fully customizable audio-visual simulator for generating realistic labeled data. An emergency-vehicle localization case study demonstrated the simulator's flexibility and the complementary value of audio and visual cues under challenging conditions. \icra{We further validated the acoustic pipeline in a sim-to-real setting: representations pre-trained exclusively on AV-Sim audio succesfully transferred to real recordings across three vehicle-classification tasks. Future work will focus on extending and improving the simulator functionalities, such as implementing a more complete strategy to handle acoustic reflections, diffractions and occlusions by scene geometry.}

%%%%%%%%%%%% ORIGINAL CONCLUSION %%%%%%%%%%%%
% In this article, we presented AV-Sim, a fully customizable audio-visual simulator designed to generate labeled and realistic data that would be impractical to obtain in a real-world campaign.
% To demonstrate its utility, we presented a use case in which a self-driving vehicle detects and localizes an approaching ambulance under diverse challenging conditions, highlighting the relevance and complementarity of audio and visual cues in multi-modal approaches, and the flexibility of our simulator. 
% %\textcolor{red}{TODO}
% \katerina{We also validated the acoustic simulation against real-world data: a self-supervised encoder pre-trained exclusively on AV-Sim audio, and probed on real recordings, loses at most 2.2 accuracy points with respect to its real-data counterpart across three vehicle classification tasks.}
% \icra{Future work will focus on extending and improving the simulator functionalities, such as implementing a more complete strategy to handle acoustic reflections, diffractions and occlusions by scene geometry.}

\bibliographystyle{IEEEtran}
\bibliography{bibliography}

\end{document}